# Fixed Memory, Long Context: Semantic Gravity Fields for Unmodified Language Models

Curtis Siemens, SemGrav Inc. (curtis@semgrav.ai). The method described here is patent pending.

---

## Abstract

A transformer’s key-value (KV) cache grows with every token it reads, so long context is usually paid for with memory, with retraining, or with a retrieval pipeline outside the model. We evaluate Semantic Gravity Fields (SGF), a training-free replacement for the KV cache of an unmodified model. SGF keeps a fixed-size field that represents the whole history the model has read, not a window of recent tokens. Beside the field it writes the exact details it may need later to an orbital memory on disk, and brings them back into the model’s context when a later turn needs them (orbital recall). On Gemma 4 E2B, a model of about 2B effective parameters trained to 128K tokens, SGF’s resident state, what it holds in RAM and GPU memory, is about 19 MB at every length from 4K to 4M tokens. On the 13 RULER tasks SGF matches or beats full KV at five of six lengths up to the trained context, finishing at 87.1 against 72.5 at 128K, and keeps going: 86.3 at 1M, 80.7 at 2M and 82.4 at 4M, where a full-KV cache would need 25.8 GB. The decline from 128K to 4M is not distinguishable from zero. A streaming cache of the same size falls to 10.6 by 128K. At 2M the curve is within a point of the strongest published result, from a 9B model retrained on about 2T tokens. These are the highest scores we found at 1M and 2M for a method that does not train the model. At 4M it is the only full RULER result we found for a method that does not train the model. Two 20,000-turn conversations (8.4M and 9.2M tokens, two model families) run with flat memory, speed and hand-checked failure rate. In a four-year, 2M-token conversation with 424 questions about facts mentioned in passing, E2B answers 71% correctly with thinking on. Most of the remaining misses come from how the model uses what orbital recall gives it, so these scores should rise with larger models.

---

## 1. Introduction

Each token a transformer reads adds keys and values to every attention layer, and each later token attends to all of them. The cache, and the work done for every new token, grow for as long as the input or conversation does. Gemma 4 E2B has one of the lightest KV layouts in current use and still needs about 6.3 KB per token: 810 MB at its 128K trained context and 25.8 GB at 4M tokens, several times the size of the model’s weights. Larger models pay more. In fp16 an 8B model such as Llama-3.1-8B needs about 128 KB per token and a 70B model about 320 KB, so a million tokens of full KV costs roughly 6 GB, 128 GB and 320 GB on the three.

Today that cost is met in one of three ways. One is hardware: bigger GPUs, paged or offloaded caches, more machines. Another is training: models redesigned or extended to a million tokens and beyond on long sequences. The third moves the problem outside the model, splitting documents into chunks, embedding them with a separate model, indexing them and pasting the best matches into the prompt. Bounded caches exist as well. Eviction and streaming keep a subset of tokens or a recent window, and lose whatever they drop. Merging-based compression keeps more of what it compresses, and a fixed-budget cache has retrieved a single passkey from a million tokens. What has not been shown is a bounded cache that holds up across a full long-context suite (multi-key and multi-value retrieval, tracing, aggregation and question answering) at such lengths, on a small model and ordinary hardware.

SGF replaces the KV cache of an unmodified, pretrained model with a field of fixed size that represents everything the model has read. It does not keep some tokens and discard others. Every token is taken into the field, recent text exactly and older history at coarser resolution, so the model attends over the whole conversation at every step while memory and per-token work stay constant. Beside the field, the same cache layer writes an orbital memory of the exact details it may need later (values, dates, names), brings them back into the model’s context when a later turn needs them, and lets them go afterwards. We call this orbital recall. Nothing is trained, there is no embedding model, vector index or retriever, and nothing is pasted into the prompt. The model also never attends over more than it was trained on, which is why an unmodified model trained to 128K can read 4M tokens.

We chose small models deliberately. Nothing in SGF depends on model size, since it replaces the KV cache of a standard transformer, but models of 1–2B are the hardest place to test it. They have the least capacity to make use of what orbital recall gives them and the smallest memory budget to work in, so we expect results on them to be a lower bound. The saving also grows with scale: full-KV cost per token rises with the model, while SGF’s resident state stays in the tens of megabytes.

A fixed-size cache has to answer two questions. Can it still recall an exact detail, such as a number, a code or a name, from deep inside a long input, on a standard benchmark where the answer can be checked? And does it beat the simplest cache of the same size, one that keeps the start of the input and the most recent tokens? This paper answers both, and a third that matters in practice: whether one conversation can run for millions of tokens at that size without its memory use, speed or coherence drifting.

**Results.** All on Gemma 4 E2B with no training and a resident state of about 19 MB at every length, except where a second model is named. Orbital memory on disk is counted separately and stays small: a median of 7.3 MB at 4M, and at most 52.4 MB for the input with the most distinct text, against 25.8 GB for a full-KV cache. Our full-KV baseline reproduces Google’s published RULER figures for E2B (82.2 and 72.5 at 32K and 128K, against 83.0 and 70.4), so every comparison here runs on a checked harness.

Through the 128K trained context, SGF is at or above full KV on RULER at five of six lengths and ends at 87.1 against 72.5. On a second set of 195 unseen samples per length at 8K and 32K the two are at parity (85.4 for full KV against 82.0 for SGF at 8K, 80.9 against 82.0 at 32K, intervals overlapping). A streaming cache given the same memory falls from 33.7 at 4K to 10.6 at 128K (§5).

Past the trained context, which the model cannot read under full KV without context-extension methods, SGF scores 83.0 at 256K, 84.6 at 512K, 86.3 at 1M, 80.7 at 2M and 82.4 at 4M. The slope from 128K to 4M is −0.81 points per doubling, with a 95% interval of −2.06 to +0.53, so by the rule we fixed before the 4M run there is no significant decline from the trained context to 4M. The curve is within about a point of MiniCPM-SALA, a 9B model retrained on about 2T tokens, at 1M and 2M, and 47–57 points above the training-free methods reported at 2M (§6).

Two 20,000-turn conversations hold flat memory, speed and failure rate throughout: 8.4M tokens on Gemma 4 E2B (19 MB against a 50 GB full-KV equivalent, 54 tok/s, about 4% of turns failing on hand-check, no loops) and 9.2M tokens on Llama-3.2-1B (32 MB, 62 tok/s, about 2%). Neither shows any rise in failures with depth (§7).

In a four-year conversation of 2.0M tokens (deep4y), E2B answers 71% of 424 questions about facts mentioned in passing with thinking on and 54% without. Orbital recall delivers the right value for the same 333 questions either way (§8).

The error analysis shows that the misses on the tracing and aggregation tasks come from the model’s use of recalled material, and it identifies the few misses that belong to orbital recall itself (§9).

**Contributions.** 1. Semantic Gravity Fields, a training-free, fixed-size replacement for the KV cache of an unmodified model. The field takes in every token read, merging older history rather than evicting it, and presents everything the model attends to at positions inside its trained range, so the model reads far past its trained context at a constant resident state (§3.1, §3.2). 2. Orbital memory and orbital recall, a memory layer beside the field that keeps exact details on disk and rehydrates them into attention when a later turn needs them, with no retrieval pipeline and nothing added to the prompt (§3.3, §3.4). 3. RULER compared head to head with full KV and with a streaming cache of equal memory, task by task, through the trained context (§5). 4. RULER to 4M tokens on a 2B-class model at a constant resident state of about 19 MB. Among the results we found (searches of arXiv and the web, December 2026; Appendix B), these are the highest full 13-task RULER scores reported at 1M and 2M for a method that does not train the model (86.3 and 80.7; the next highest we found are 84.0 at 1M, for a method applied to a base model already trained to 1M, and 34.0 at 2M), and the only ones at these lengths from a method whose resident memory does not grow with the input. At 4M it is the only full RULER result we found for a method that does not train the model; the one other, SubQ Savant (92.6, self-reported), comes from a model trained on multi-million-token sequences. 5. Depth results: the field alone carries 8–9M-token conversations on two model families with flat memory, speed and failure rate, and a four-year conversation benchmark scored by the age of each fact (§7, §8). 6. An error analysis that separates what orbital recall delivered from what the model did with it (§9).

**Scope and disclosure.** SGF is patent pending, and this paper is primarily an empirical study. Section 3 gives the data structures, the position mapping and the control flow, including the exact merge and position arithmetic, but not the full merge-cost function, the gates that decide what orbital memory stores, the scoring used to select records for recall, or most configuration values, and we do not release code. To compensate, we release every plan, input hash, output, score and log (§11) and offer to run third-party inputs. Three limits on our claims belong at the outset: SGF does not correct the model’s own mistakes; exact counting over a whole text (every occurrence of a word across millions of tokens) is approximate at a fixed size; and all results are our own, on two model families at 1–2B, and await independent verification (§10, §11).

Section 2 places SGF among other long-context approaches and §3 describes how it works. Section 4 gives the setup, §5 and §6 report RULER within and beyond the trained context, §7 covers the depth runs and §8 the four-year conversation. Section 9 analyzes the errors, and §10 and §11 cover limitations and reproducibility.

---

## 2. Background and related work

**The cost of the KV cache.** Autoregressive decoding keeps each layer’s keys and values for every past token, so the cache grows linearly with context. Gemma 4 E2B already has one of the lightest layouts in use (one KV head, 15 of 35 layers holding their own KV, sliding-window layers capped) and still needs about 6.3 KB per token: 31 MB at 4K, 810 MB at 128K and 25.8 GB at 4M (Table 3). On larger models the per-token cost is an order of magnitude higher, and an 8B model’s fp16 cache at 1M is on the order of 100 GB.

**Approaches to long context.** Each existing approach pays for length somewhere.

*Models trained for long context.* UltraLong extends Llama-3.1-8B to 1M, 2M and 4M by continued training. MiniCPM-SALA converts a 9B model into a sparse and linear attention hybrid with about 2T tokens of continued training, and Qwen2.5-1M and GLM-4-9B-1M also extend context through training. These spend training compute, and apart from their linear layers they still keep a full cache for some or all layers.

*Eviction, streaming and other bounded caches.* Compression and eviction methods (H2O, SnapKV and their successors) keep the past tokens that attention statistics rank highest. Streaming methods such as StreamingLLM keep a few initial “sink” tokens and a recent window. InfiniPot (Kim et al., 2024) and LaCache (Shi et al., 2025) hold a fixed budget on an unmodified model by repeatedly compacting the cache, and both run past the trained length; InfiniPot reports single-passkey retrieval up to 1M tokens with a 4K-entry cache. All of these bound memory, and all discard what falls outside the budget. In ILRe’s evaluation on an 8B model, SnapKV and StreamingLLM ran out of memory from 128K and full attention from 512K.

*Merging rather than evicting.* Closest in spirit to the field are methods that merge KV entries instead of dropping them. CaM folds the values of entries about to be evicted into retained ones (Zhang et al., 2024); KVMerger merges runs of consecutive entries with similar keys (Wang et al., 2024); D2O merges each evicted entry into its most similar retained entry (Wan et al., 2025); WeightedKV discards keys and merges values by attention-weighted averaging (Yuan et al., 2025); GRKV adjusts the retained keys and values by ridge regression toward the full cache’s attention output and reports the full RULER suite at 16K (Peng et al., 2026); and Dynamic Memory Compression learns when to merge through continued pre-training (Nawrot et al., 2024). The nearest prior work is AsymKV (Cui and Xu, 2025) and its successor KVSlimmer (Liu et al., 2026). Both are training-free and compress chunk by chunk to a fixed absolute budget (2,048 entries by default) by merging adjacent keys, and AsymKV weights each merged entry in the attention normalization by the number of tokens it represents. With an 8,192-entry cache on Llama-3.1-8B they report overall scores at or just above full context on LongBench v2 (30.0 and 30.2 against 30.0), whose contexts run from 8K to 2M tokens. Weighting attention by the size of merged entries also has a precedent in Token Merging for vision transformers (Bolya et al., 2023).

SGF shares the fixed absolute budget and the size-aware attention of this line of work. It differs in what it merges, how it presents the result and what it is tested on. Pairs are chosen by the distance between key centroids anywhere in the field rather than by adjacency, and keys and values are both merged as mass-weighted centroids. Keys are merged before rotary position is applied and re-positioned at read time (§3.1, §3.2), which is what lets an unmodified model run past its trained length. A second tier keeps the exact details that merging cannot (§3.3). And the evaluation is the full RULER suite, exact-recall tasks included, at up to 32 times the trained context; we found no RULER results for merging-based caches beyond 16K. We do not compare against these methods directly (§10).

*Training-free extension with sparse attention.* InfLLM, InfiniteHiP, ReAttention, dual chunk attention (DCA) and, most recently, PickPack run an unmodified model past its trained length by remapping positions into the trained range and attending to a selected part of the past. They bound the attention computation but not the memory: the full KV cache is kept, on the GPU or offloaded to host memory. Measured by RecSA on the original Qwen3-4B, whose training length is 32K, InfLLM, InfiniteHiP and DCA score 25.7–36.6 on RULER at 1M, and InfLLM and InfiniteHiP 24.2 and 34.0 at 2M. Two elements of this literature are close to SGF’s position handling: ReAttention caches keys without positional information and applies position only after selection, and RecSA, which trains its model, stores keys before rotation and gives each attended entry a position local to its candidate list. SGF also stores keys before rotation, but it positions a bounded set of merged entries that together stand for the whole history, rather than a selected subset of a cache kept in full. A recent training-free patch to llama.cpp (Retrofitting Unbounded Context, 2026) limits the GPU cache to a near and a far window but stores every past key and value on the host, 128.5 GiB at 1M on Mistral-7B; it reports RULER up to 128K. PickPack reports RULER up to 128K and needle and question-answering retrieval up to 4M.

*Training-free compression of the input.* ILRe (2025) compresses context through intermediate layers under a 4K token budget and reports RULER at 1M on 8B models (79.8–84.0). It keeps one layer’s keys at full length, so its memory still grows with the input. NoteBank (Li et al., 2026) adds a training-free store to linear recurrent models and reports six RULER retrieval tasks at 1M (70.3% on average), on recurrent rather than attention models.

*Trained memory architectures.* State-space models, Infini-attention and recurrent memory transformers build memory into the weights and need training. Hierarchical sparse attention models, pretrained from scratch with a short context, report a subset of RULER (single and multi-query needles and variable tracking) to 16M and 32M tokens (Leng et al., 2025; Hu et al., 2025); they are new architectures rather than additions to an existing model, and they retrieve from a store of past chunks that grows with the input.

*Retrieval-augmented generation (RAG).* RAG splits text into chunks, embeds them with a separate model, stores them in an external index and inserts the best matches into the prompt. Published RAG on an 8B model scores 48.4 on RULER at 1M (reported by ILRe). Conversation-memory systems evaluated on LongMemEval (Wu et al., 2025) follow the same pattern with large answer models. Orbital memory is also a store consulted at query time, and we do not claim otherwise; it differs in where it lives and how its content returns, and each of its elements has a precedent. EM-LLM segments its input into events by token surprisal and, like InfLLM, retrieves stored keys and values of past tokens into attention (Fountas et al., 2025); CacheBlend reuses precomputed KV states of documents (Yao et al., 2024). Orbital memory differs in storing statements as text and rebuilding their keys and values on demand (§3.4), so that what it stores is orders of magnitude smaller than the cache it stands in for (Table 3).

**Where SGF fits.** SGF is a bounded replacement for the KV cache inside the inference runtime of an unmodified model. Its resident state is set by configuration, not by length. Alongside it SGF keeps an orbital memory, written by the model’s own inference pass as it reads, held on disk, and brought back into attention when it becomes relevant. There is no separate embedding model, vector database or retriever, and recalled material re-enters attention instead of being inserted into the prompt as text. From the user’s side the workflow is the same as full KV: one long message, with no chunking, no index to build and no query rewriting.

**RULER** (Hsieh et al., 2024) is a synthetic long-context benchmark of 13 tasks in four groups: needle-in-a-haystack retrieval (single, multi-key, multi-value, multi-query), multi-hop tracing (variable tracking), aggregation (common and frequent words) and question answering (SQuAD, HotpotQA). A model’s “effective length” is the longest length at which it stays above 85.6, Llama-2-7B’s score at 4K. Published RULER results at long lengths are collected in Table 4b (§6).

---

## 3. How SGF works

SGF replaces the KV cache of an unmodified, pretrained model at inference time. It has two tiers: a resident field, which the model attends over at every step, and orbital memory, which the same layer writes to and draws on as the conversation needs. Both are part of the cache layer itself. Nothing is added to the model’s weights, and no separate embedding model, vector index or external service is involved.

We use three terms throughout. The **resident state** is what SGF holds in RAM and GPU memory while it runs; **orbital memory** is what SGF writes to disk as it reads; and **orbital recall** is the operation that brings stored material back into the model’s attention.

### 3.1 The field

**What each layer holds.** At every step the model attends over one read per field layer, laid out as

```
[anchor][gist wells][recalled pool][bridge][window][current token]
```

The *anchor* is a leading block, normally the system prompt, held exact and never merged or evicted, so instructions keep full fidelity however long the session runs. The *gist field* holds a fixed maximum number of wells per KV head. The *bridge* holds a small batch of tokens that have left the window and are waiting to be absorbed; they are still attended. The *window* holds the most recent tokens exactly. The *recalled pool* holds the entries orbital recall brings back for the current turn (§3.4). Every tier has a fixed upper size, so the read has the same shape at every length.

On Gemma 4 E2B only part of the cache grows. Of its 35 layers, 15 hold their own KV and 20 share KV with an earlier layer; of the 15, 3 are global-attention layers and 12 are sliding-window layers. SGF serves the 3 global layers. The sliding-window layers keep their own exact ring of recent tokens under the model’s own sliding mask, and the shared layers need no state. The field therefore bounds exactly the part of the cache that would otherwise grow.

**A well.** Each well stores a key centroid $\kappa$ and a value centroid $\nu$, a mass $M$ and a representative position $p$ on the true token axis, along with bookkeeping on how much the model reads it and which topics its content came from.

**Position-free storage.** Keys are stored before rotary position is applied. Written in the rotate-half convention, with $\cos(t)$ and $\sin(t)$ taken from the model’s own rotary frequencies, rotation to position $t$ and its inverse are

$$k_{post} = k_{pre} \cos(t) + \mathrm{rot}\left(k_{pre}\right) \sin(t), \qquad k_{pre} = k_{post} \cos(t) - \mathrm{rot}\left(k_{post}\right) \sin(t),$$

applied to the dimensions the model rotates; any others pass through unchanged. The rotation is orthogonal in each pair of dimensions, so the inverse is exact and needs no calibration. All merging happens on $k_{pre}$. Merging keys after rotation mixes rotary phases from different positions and corrupts them; merging before rotation does not. Every read rotates each stored key to the position that read uses (§3.2).

**Absorption.** When the bridge holds a batch, the batch is absorbed. Tokens that act as attention sinks (punctuation, chat-template markup and special tokens) are filtered out. Every other token becomes a new well whose key is its own exact key, de-rotated. Until a layer holds more than its budget of wells nothing is merged, so the field is lossless up to its budget. During a long input, each chunk’s overflow is absorbed before the next chunk is read. A new conversation turn is fed as a delta against the existing field and window; earlier context is never re-encoded.

**Merging.** When a layer holds more wells than its budget, it merges pairs until it is back at the budget. In the ordinary case two wells $i$ and $j$ merge by mass:

$$M' = M_i + M_j, \quad \kappa' = \frac{M_i \kappa_i + M_j \kappa_j}{M'}, \quad \nu' = \frac{M_i \nu_i + M_j \nu_j}{M'}, \quad p' = \frac{M_i p_i + M_j p_j}{M'}$$

The pair merged is the one with the lowest merge cost. Its main term is the distance between the two pre-rotation key centroids, so redundant content tends to merge first and distinctive wells survive longest. Further terms protect wells the model is actively reading, merge heavy wells last (which prevents a single runaway centroid that draws attention and drives confabulation), and keep content from different topics apart. Each gist well’s attention logit also receives an additive bias that grows with its mass, so a well that stands for more of the history carries more weight.

**Maintenance.** There is no recency-based eviction. Old content is merged with similar content, and a well that has gone stale can be replaced by a fresh token. Wells near the conversation’s current focus are protected and stale topics coarsen first, so the budget follows the conversation. When a merge would average a long-lived, blurred well with a sharper young one, the young well’s content is kept, so old wells stay sharp rather than blurring. A well that has monopolized a head’s attention for too long is released. An online topic codebook, built from the model’s own keys, tracks which topics each well’s content came from.

## 3.2 The read-position frame

A model trained with rotary embeddings to a maximum position degrades when it attends across relative distances it never saw. SGF never shows it one. Each position presented to the model at read time is mapped into a fixed frame $[0, A + S]$, where $A$ is the anchor length and $S$ the frame span. On Gemma 4 E2B the model reads positions 0 to 1,071 at 4K tokens and at 4M tokens alike, against a trained range of 131,072. The sliding-window layers use the same frame, and the model’s own sliding mask keeps each of their queries to its most recent 512 tokens. Everything that maintains the field runs on true token age; only the positions the model sees are bounded.

**Layout.** Let $L$ be the true length, $W$ the window, $B$ the bridge and $A$ the anchor. While $L \leq A + S$ the map is the identity. Past that, the anchor keeps positions 0 to $A - 1$; the gist wells occupy a band from $g_{far} = A$ to $g_{near} = A + S - W - B - 1$; the bridge and window sit at contiguous positions behind the query; and the query, the token being decoded, is pinned at $A + S$. The window’s geometry relative to the query is therefore the same at every depth.

**Age map.** A well with representative position $p$ has age $a = \max(L - p, W + B)$. With $p_{old}$ the oldest representative position in the field and $D = \max\left(L - p_{old} - W - B, 1\right)$, its normalized age is $u = \text{clamp}((a - (W + B))/D, 0, 1)$ and its frame position is $g_{near} - u\left(g_{near} - g_{far}\right)$. Older wells sit farther from the query, the oldest at the far edge of the band.

**Spacing.** Young wells would otherwise stack at the near edge. A minimum-gap pass spreads them: with $n$ wells and $gap = \min\left(1, \left(g_{near} - g_{far}\right)/\max(n - 1, 1)\right)$, wells are sorted by provisional position, the well of rank $i$ is clamped into $\left[g_{far} + i \cdot gap, g_{near} - (n - 1 - i) \cdot gap\right]$, giving $x'_i$, and one upward pass sets $x_i = \max_{j \le i}\left(x'_j - j \cdot gap\right) + i \cdot gap$. Consecutive wells end up at least one gap apart, in age order, and the band is never exceeded.

**Rotation at read time.** Gist keys are rotated from $k_{pre}$ to their frame positions whenever the frame moves (an absorption, a merge or a new turn). Window and bridge keys are stored with the position they were rotated at and are moved into the frame by one composed rotation $R\left(x_{frame} - x_{stored}\right)$, since rotary rotations compose. In the llama.cpp integration this shift runs inside the decode graph.

This is how an unmodified model trained to 128K answers over 4M tokens (§6) and holds a 9.2M-token conversation (§7), with no retraining and no position-extension method. Unlike methods that keep every past key and value and place a selected subset inside the trained range (§2), the frame positions a bounded set of merged wells that together stand for the whole history.

## 3.3 Orbital memory

The field represents the whole history, but at a fixed size it cannot keep every exact detail of millions of tokens: a phone number, a date, a value that changed later. Orbital memory holds those. It keeps statements as text with their positions, under fixed budgets; it does not keep the past keys and values the model attends over.

**What is written.** After each user turn is fed, the turn is split into statement units, and a unit is written only if it passes a set of gates. One of them uses the model’s own surprisal, measured as it read the unit, so that what the model found unpredictable is what gets kept.

**The record.** Each record holds the statement’s text, the true position of the user segment it came from, the exact user-turn text at that position, a span of the text immediately before it, and the day it was told. When a later statement updates the same thing (a new quote, a rescheduled date), the record takes the new value and the old one is kept as a linked retired copy, so a question about history can still reach it.

**Budgets.** Records share a RAM budget and a disk budget. Records not used recently move to disk while RAM keeps a small index entry for each, and any record a turn could select is brought back before selection runs, so that paging does not change which records can be selected. Orbital memory’s size on disk is reported next to the resident state (Table 3) and never folded into it.

## 3.4 Orbital recall

Orbital recall runs on the user’s text before that text is fed, so the prompt itself is read with the recalled content in view. A follow-up to the previous answer recalls nothing unless it asks to be reminded, and a record whose turn is still in the exact window is skipped.

**Selection.** Candidates are records that share content words with the prompt. Selection combines how rare those words are in the store, the model’s own attention from the prompt to each candidate, links between records that let one fact lead to another, the time a record was told, and its update history.

**Rehydration.** Selected records reach the model as keys and values, not as text. A second llama.cpp context on the same loaded model, sharing its weights, re-prefills each record from position 0 behind its own original preceding context: [system prompt][the text that came just before the record][the record, in its user-turn markup]. Only the record’s own keys and values are kept. Because they are rebuilt in the context the statement was first read in, rather than from the sentence in isolation, they are close to what the model built the first time. In the field layers the keys are then rotated into the frame and placed close behind the bridge and window, so recalled content reads as recent but behind the live window. They enter the recalled pool for the current turn only and are removed at the start of the next. Nothing is added to the prompt or the system prompt.

Orbital recall is not limited to matching one fact to one question. The benchmarks exercise several behaviors: exact strings back from anywhere in the input (RULER single and multi-key needles), sets rather than single members (multi-value, multi-query), facts that depend on other facts (variable tracking, HotpotQA), the current value after an update and the time a fact was stated (deep4y), and details mentioned once with nothing marking them as important (deep4y).

### 3.5 Long inputs

A long user message is treated as a document. Its body is split from its tail, the question at the end. The body is fed in chunks and absorbed into the field as it goes, while its statement units are written to a per-document store; orbital recall then runs on the tail, and the tail is fed last. The model reads the text once, with no separate indexing pass, and a 4K-token prompt and a 4M-token document go through the same path at the same footprint as a conversation. Questions about a whole text, such as its most frequent words, draw on a summary record of word frequency written at the end of reading; this is where a bounded footprint is most visibly approximate (§10).

### 3.6 One turn, in outline

```
on user turn (text):
    clear the previous turn's recalled pool
    if text is long:                        # §3.5
        body, text = split(text)            # text is now the tail (the question)
        feed(body); write the body's statement units to a per-document store
    bring back any paged-out records this turn could select
    picks  = select(text)                   # §3.4, unless a follow-up
    blocks = rehydrate(picks)               # second context, original preceding text
    place blocks in the recalled pool at frame positions, close behind the window
    feed(text)
    write the turn's statement units that pass the gates to orbital memory
    generate: each token reads [anchor][gist][recalled][bridge][window][token] at frame
              positions; tokens leaving the window -> bridge -> absorb
    page records not used recently to disk while over budget

feed(x): in chunks; tokens leaving the window -> bridge -> absorb; merge any layer over budget
```

One SGF configuration was used for every RULER run, at every length (§4).

---

## 4. Experimental setup

**Model and hardware.** Gemma 4 E2B (instruction-tuned), as a Q8_0 GGUF run through llama.cpp. Every result in this paper comes from one consumer desktop: an NVIDIA RTX 5070 Ti (16 GB), an AMD Ryzen 7 5800X3D and 64 GB of DDR4-3600. E2B’s trained context is 131,072 tokens, and the same GGUF serves every arm.

**Arms.** We compare three ways of holding the context.

*SGF.* Each sample runs through our runner with one SGF configuration, developed on earlier RULER runs well below 128K, fixed before these experiments and used unchanged at every length and in every run (resident state about 19 MB), with orbital memory on. Later builds of the runner changed only the speed of very long inputs, and each was checked to give byte-identical answers and memory stores to the one before it.

*Full KV.* Stock `llama-server` with a context large enough for the longest input, and the same system prompt, chat template, decoding settings and answer cap. Run up to 128K, E2B’s trained length.

*Streaming at equal memory.* Stock `llama-server` with its context capped at the number of tokens whose KV fits in about 18 MB, SGF’s median resident state. On E2B that is 1,024 tokens: 6,144 bytes per token for the full-attention layers plus a fixed, measured 12 MB or so for the sliding-window layers. Inputs longer than the window keep their first 4 tokens and their most recent ones. RULER puts the question at the end, so it is always kept. We call this arm “sinks plus a recent window at equal memory”; it is not an exact StreamingLLM implementation.

*Why there is no RAG arm.* A retrieval pipeline is a different system rather than a different cache: it adds an embedding model and an index outside the model, rewrites the prompt, and changes the workflow from one long message to a query against prepared documents. The comparisons here hold the model, the prompt and the workflow fixed and vary only how the context is held. For readers who want the retrieval comparison, the published figure is RAG on an 8B model at 48.4 on RULER at 1M (reported by ILRe; §2), against SGF’s 86.3 on a 2B model. RULER also contains tasks that returning the best-matching passages does not settle. Variable tracking follows a value through a chain of assignments spread across the input, where each link must come back with the next; SGF leads full KV on it at every length (§5). Common and frequent words ask about the whole text, with no passage that holds the answer. And in long conversation the field alone supplies values that orbital recall did not bring back (§8).

**Data.** RULER’s official generator with the Gemma 4 E2B tokenizer and the 13 standard tasks, at 4K–128K for all arms and 256K, 512K, 1M, 2M and 4M for SGF alone. Each length has 5 samples per task, 65 in all. At 8K and 32K we also ran a second set of 20 samples per task (260 per length) through all three arms on identical inputs. RULER’s generator uses a fixed random seed, so samples 0–4 of that set repeat the main set and samples 5–19 are new, giving 195 unseen samples per length.

**Delivery.** Each sample is a single user message holding RULER’s full input, context and question together, as a user would paste it. Thinking is off, decoding is greedy, and answers are capped at 128 tokens.

**Scoring.** We report RULER’s own metric (string match: all-match for most tasks, part-match for multi-value and multi-query) and hand-checked every QA miss in both arms. One scoring artifact affects the comparison. Full KV answered “Denmark, Iceland, and Norway” at 16K, 64K and 128K, which is correct but scores 0 against the reference “Denmark, Iceland and Norway”. Credited, it raises full KV’s average by 1.5 points at those three lengths (to 86.8, 79.8 and 74.0); SGF is unaffected. The tables use RULER’s scoring, and the hand-checked figures are given here so the two can be compared.

**Statistics.** Intervals are 95% bootstrap intervals, resampling samples within each task (10,000 resamples) and averaging the task means. Trends are least-squares fits of the RULER average against $\log_2$ of the input length, with intervals bootstrapped over samples. The test for a decline beyond the trained context was fixed before the 4M run:

the fit over 128K–4M is reported whatever it shows, and “no significant decline” is claimed only if its 95% interval includes zero.

**Harness check.** Our full-KV scores for E2B match Google’s published RULER figures for the model without thinking (Gemma 4 technical report, Table 9: 83.0 at 32K and 70.4 at 128K; ours are 82.2 and 72.5).

**Speed.** Prefill rate comes from the runner. Decode rate is measured token to token from the per-token log, because the runner’s own decode figure includes the end-of-turn memory write, which dominates on answers of one to three tokens.

---

## 5. RULER through the trained context

**Table 1. RULER average (13 tasks, 65 samples per length) with 95% bootstrap intervals.** Figure 1 plots the same data.

| Length | Full KV | SGF | Streaming, equal memory (~18 MB) |
| --- | --- | --- | --- |
| 4K | 90.3 [87.2, 92.3] | 91.4 [87.7, 94.8] | 33.7 [27.1, 40.9] (keeps 21.4% of the input) |
| 8K | 86.8 [82.2, 90.8] | 83.4 [77.7, 88.9] | 22.7 [15.5, 30.5] (keeps 10.3% of the input) |
| 16K | 85.3 [80.1, 90.0] | 88.3 [82.8, 93.7] | 16.5 [11.9, 21.4] (keeps 5.0% of the input) |
| 32K | 82.2 [78.0, 86.5] | 86.2 [81.7, 90.3] | 12.6 [8.2, 17.8] (keeps 2.5% of the input) |
| 64K | 78.2 [73.4, 82.9] | 85.4 [80.5, 90.2] | 9.7 [6.2, 13.8] (keeps 1.2% of the input) |
| 128K | 72.5 [67.7, 77.3] | 87.1 [81.4, 92.3] | 10.6 [6.2, 15.9] (keeps 0.6% of the input) |

Intervals are bootstrapped over samples within each task (10,000 resamples), with task means averaged.

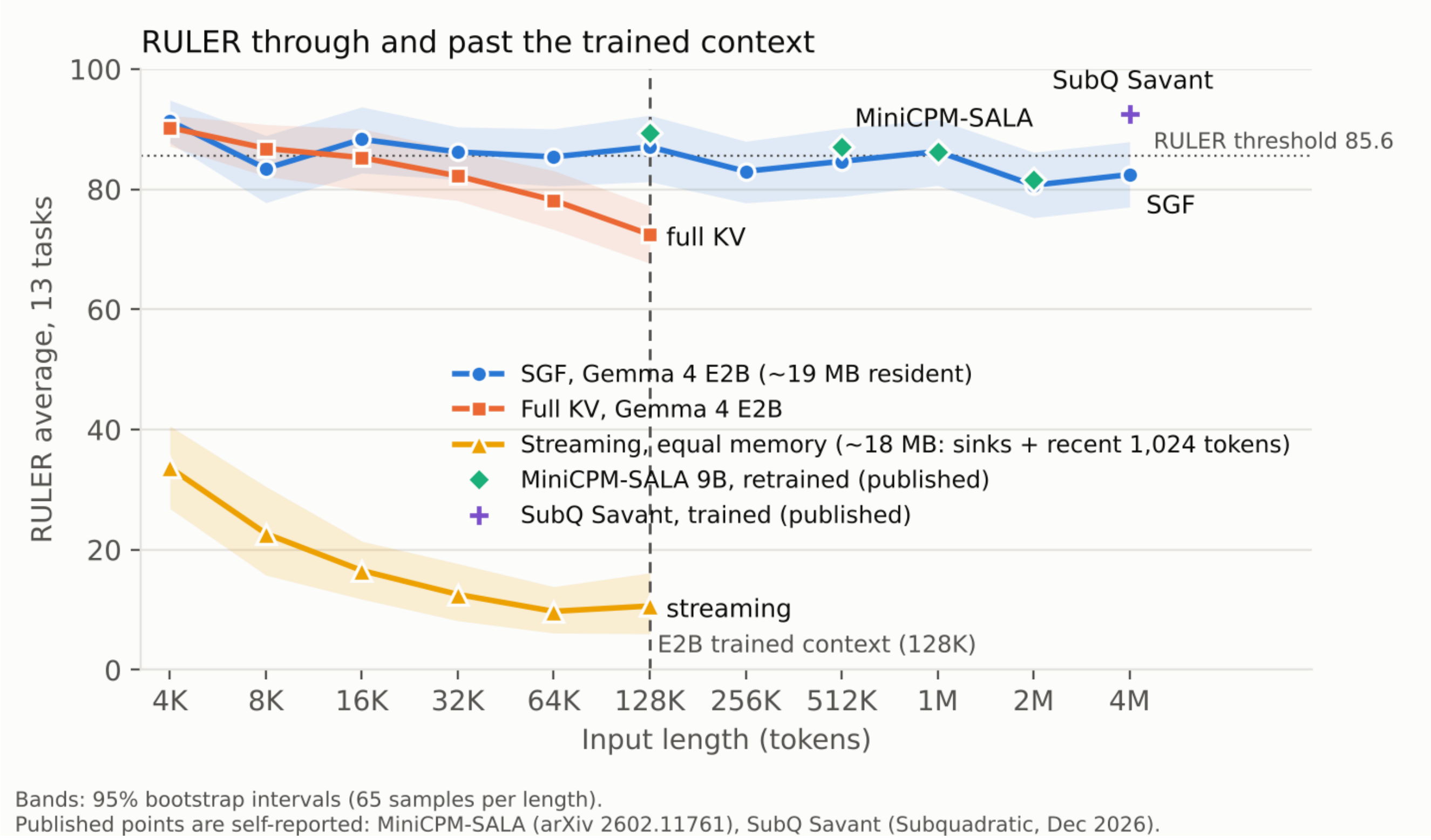

Figure 1. RULER average against input length for SGF, full KV and streaming at equal memory, with 95% bootstrap intervals; published MiniCPM-SALA points and SubQ Savant at 4M for reference.

SGF is at or above full KV at five of the six lengths. The exception is 8K, where it trails by 3.4 points with the intervals overlapping. Full KV loses 17.8 points between 4K and 128K, about 3.4 per doubling, while SGF’s 128K score (87.1) is 4.3 points below its 4K score and within the intervals. At 128K, SGF’s interval lies wholly above full KV’s (81.4–92.3 against 67.7–77.3).

**Table 1b. 20 samples per task at 8K and 32K** (identical inputs in all three arms; thinking off).

| | 8K, all 20 | 8K, new 15 | 32K, all 20 | 32K, new 15 |
| --- | --- | --- | --- | --- |
| Full KV | 85.7 [83.2, 88.0] | 85.4 [82.5, 88.1] | 81.2 [78.7, 83.7] | 80.9 [78.1, 83.6] |
| SGF | 82.4 [79.4, 85.3] | 82.0 [78.6, 85.5] | 83.1 [80.2, 85.9] | 82.0 [78.6, 85.4] |
| Streaming, equal memory | 23.5 [20.1, 27.0] | 23.7 [20.0, 27.7] | 10.0 [8.1, 12.1] | 9.2 [7.3, 11.2] |
| *QA hand-checked: full KV / SGF / streaming* | *86.5 / 83.9 / 23.5* | | *82.7 / 83.9 / 10.4* | |

Four times the samples give the same picture. Full KV leads at 8K by about 3 points and SGF leads at 32K by about 2, with overlapping intervals at both lengths: parity within the trained context, with SGF pulling ahead from 32K. There is no sign that SGF was fitted to the original samples. On the 195 new samples per length it scores 82.0 at both 8K and 32K, against 83.4 and 86.2 on the original five per task, and full KV moves by about as much (85.4 against 86.8, 80.9 against 82.2). The 130 SGF samples that repeat the main set, run a week later on a later build, gave byte-identical answers, and so did full KV’s.

Per task at 8K, full KV and SGF score 0 and 41 on variable tracking, 89 and 70 on common words, 93 and 75 on frequent words, and 80 and 65 and 55 and 40 on the two QA tasks. Both score 100 on the needle tasks except multi-query (100 and 89) and multi-value (98 and 91). At 32K the same pairs are 8 and 33 on variable tracking, 44 and 69 on common words, and 95 and 62 on frequent words. We hand-checked QA with the same rule in every arm, crediting an answer that gives the reference without an article, preposition or qualifier, or in another format (“1986 to 2013” for “from 1986 to 2013”, “Robert Erskine Childers” for “Robert Erskine Childers DSC”, “1969until1974”). That credits 4 further answers at 8K and 2 at 32K for SGF, 2 and 4 for full KV, and 0 and 1 for streaming, out of 40 QA samples per arm and length.

**Table 2. Per-task scores, full KV / SGF / streaming at equal memory.** Figure 2 shows the same data as heat maps.

| Task | 4K | 8K | 16K | 32K | 64K | 128K |
|---|---|---|---|---|---|---|
| niah_single_1 | 100 / 100 / 0 | 100 / 100 / 20 | 100 / 100 / 0 | 100 / 100 / 0 | 100 / 100 / 0 | 100 / 100 / 0 |
| niah_single_2 | 100 / 100 / 20 | 100 / 100 / 20 | 100 / 100 / 0 | 100 / 100 / 0 | 100 / 100 / 0 | 100 / 100 / 0 |
| niah_single_3 | 100 / 100 / 0 | 100 / 100 / 0 | 100 / 100 / 0 | 100 / 100 / 0 | 100 / 100 / 0 | 100 / 100 / 0 |
| niah_multikey_1 | 100 / 100 / 20 | 100 / 100 / 20 | 100 / 100 / 0 | 100 / 100 / 20 | 100 / 100 / 20 | 100 / 100 / 20 |
| niah_multikey_2 | 100 / 100 / 0 | 100 / 100 / 0 | 100 / 100 / 0 | 100 / 100 / 0 | 100 / 100 / 0 | 100 / 100 / 0 |
| niah_multikey_3 | 100 / 100 / 40 | 100 / 100 / 20 | 100 / 100 / 0 | 100 / 100 / 0 | 100 / 100 / 0 | 100 / 100 / 0 |
| niah_multivalue | 100 / 100 / 25 | 95 / 90 / 10 | 95 / 90 / 5 | 90 / 100 / 0 | 90 / 100 / 0 | 70 / 100 / 0 |
| niah_multiquery | 100 / 95 / 20 | 100 / 100 / 15 | 100 / 100 / 10 | 100 / 100 / 0 | 100 / 100 / 0 | 70 / 95 / 5 |
| vt | 0 / 36 / 16 | 0 / 48 / 16 | 12 / 60 / 0 | 12 / 24 / 8 | 4 / 36 / 0 | 0 / 52 / 0 |
| cwe | 100 / 70 / 90 | 80 / 60 / 54 | 68 / 58 / 40 | 40 / 70 / 2 | 22 / 94 / 0 | 2 / 78 / 0 |
| fwe | 93 / 87 / 67 | 93 / 87 / 60 | 93 / 80 / 80 | 87 / 67 / 93 | 100 / 60 / 87 | 100 / 67 / 73 |
| qa_1 | 100 / 100 / 100 | 100 / 60 / 20 | 80 / 100 / 60 | 100 / 100 / 20 | 60 / 80 / 0 | 60 / 80 / 20 |
| qa_2 | 80 / 100 / 40 | 60 / 40 / 40 | 60 / 60 / 20 | 40 / 60 / 20 | 40 / 40 / 20 | 40 / 60 / 20 |

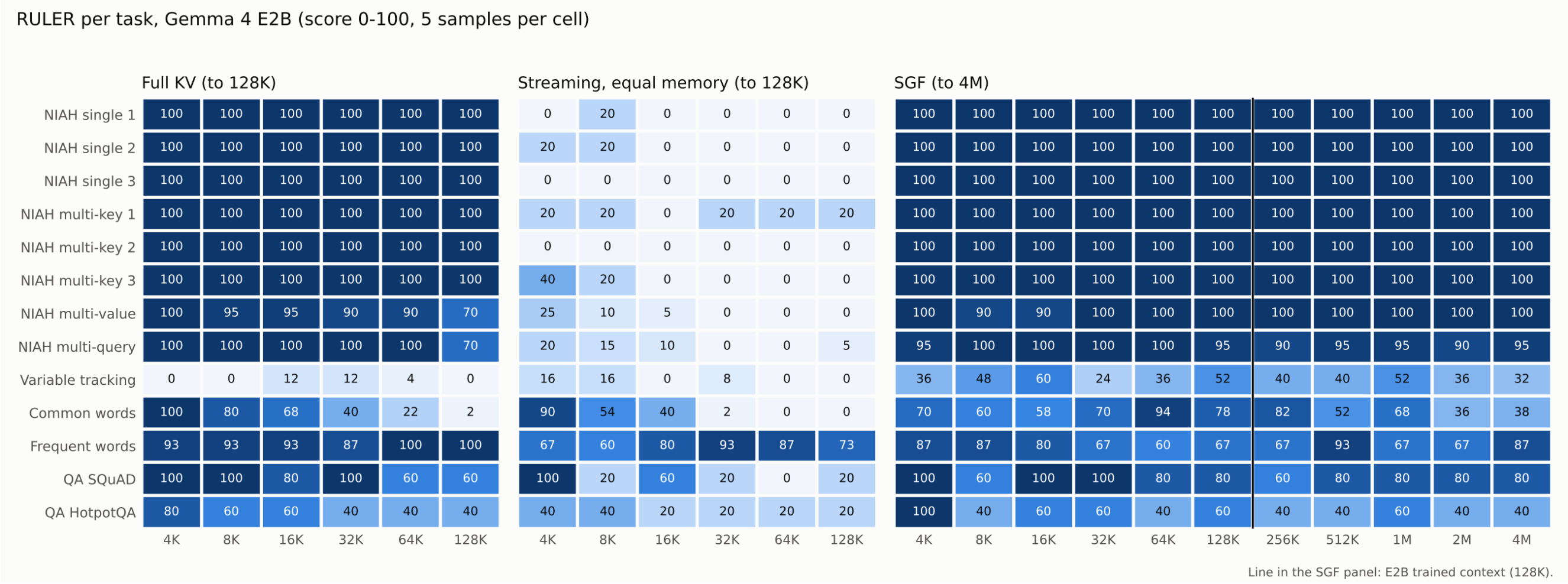

Figure 2. Per-task RULER scores for full KV and streaming (to 128K) and SGF (to 4M).

**Equal memory.** Given the same 18 MB or so, the streaming cache keeps the first 4 tokens and the last 790 or so of each input: 21% of a 4K input and 0.6% of a 128K one. Its average falls from 33.7 at 4K to 10.6 at 128K. The needle tasks show why. The needles sit in the part it drops, so it scores 0–40 on them at 4K and close to zero from 16K on, where SGF and full KV both score 100. Streaming does score when the answer is near the end (QA_1 is 100 at 4K) and on frequent words (60–93), whose words are spread evenly through the text, so that a recent slice is already a fair sample. That is the one task where streaming beats SGF, from 32K on. The two bounded arms spend the same space on different things: streaming’s 18 MB holds a recent slice of the input, and SGF’s 19 MB field represents all of it, with orbital memory alongside for the exact details.

Between full KV and SGF the differences are concentrated in a few tasks. Full KV leads on frequent words at every length, by more from 32K on, because the task counts occurrences across the whole text and SGF’s bounded footprint cannot hold every one (§10); it also leads on common words from 4K to 16K. SGF leads on variable tracking at every length (24–60, against 0–12 for E2B with the full text in view), on common words from 32K, and on multi-value and multi-query at 128K, where full KV drops to 70. Both arms score 100 on every single and multi-key needle task at every length.

**Table 3. Footprint and prefill speed by length** (medians over 65 samples per length). Figure 3 plots memory against length.

| Length | Full-KV cache (E2B) | SGF resident state | SGF incl. memory caches (max) | Orbital memory on disk (median / max) | Prefill tok/s, full KV / SGF |
| --- | --- | --- | --- | --- | --- |
| 4K | 31 MB | 18.4 MB | 22.0 MB | 0.04 / 0.05 MB | 25,196 / 995 |
| 8K | 56 MB | 18.5 MB | 22.6 MB | 0.10 / 0.12 MB | 25,720 / 915 |
| 16K | 106 MB | 18.5 MB | 23.4 MB | 0.20 / 0.25 MB | 21,316 / 885 |
| 32K | 207 MB | 18.5 MB | 23.5 MB | 0.40 / 0.48 MB | 15,196 / 870 |
| 64K | 408 MB | 18.4 MB | 23.3 MB | 0.79 / 0.98 MB | 9,406 / 838 |
| 128K | 810 MB | 18.6 MB | 23.7 MB | 1.6 / 2.0 MB | 5,284 / 796 |
| 256K | 1.6 GB | 18.5 MB | 23.3 MB | 3.2 / 3.7 MB | not run / 722 |
| 512K | 3.2 GB | 18.6 MB | 24.1 MB | 6.3 / 7.3 MB | not run / 770 |
| 1M | 6.4 GB | 18.7 MB | 24.6 MB | 7.3 / 13.2 MB | not run / 757 |
| 2M | 12.9 GB | 18.6 MB | 24.8 MB | 7.3 / 26.2 MB | not run / 853 |
| 4M | 25.8 GB | 18.6 MB | 24.9 MB | 7.3 / 52.4 MB | not run / 850 |

Full-KV sizes are the harness’s figure for E2B, measured where full KV ran (up to 128K) and computed beyond that. The resident state does not move with length: 18.4 MB at 4K, 18.6 MB at 2M and at 4M. The “incl. memory caches” column adds the in-RAM caches that orbital memory works through, which are held under a fixed budget. Orbital memory on disk grows with the amount of distinct text read, from a median of 0.04 MB at 4K to 3.2 MB at 256K and 7.3 MB at 1M, 2M and 4M. The largest stores come from the inputs with the most distinct text (multi-key 2 and HotpotQA), and these do grow with length: 26.2 MB at 2M and 52.4 MB at 4M. We report it next to the resident state rather than inside it.

Orbital recall also uses fixed working buffers of up to 157 MB, the same at 4K as at 4M. Like the model’s own compute buffers (967 MB for E2B under llama.cpp), they are scratch space for computation rather than a store of what was read, so we leave both out of the cache comparison and list them here so the total is clear.

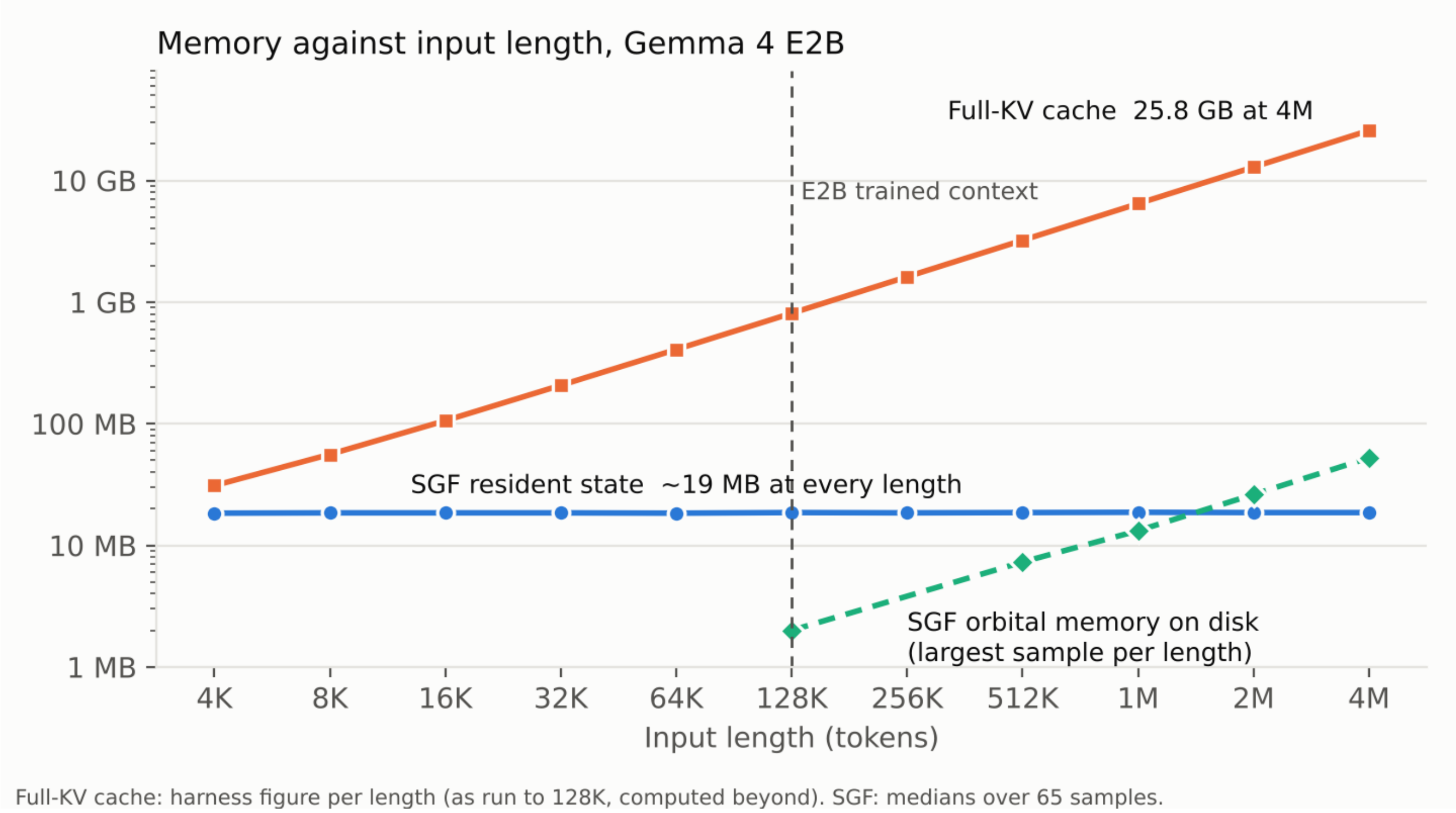

Figure 3. Memory against input length: the full-KV cache, SGF’s resident state, and SGF’s orbital memory on disk.

**Speed.** Full KV is faster wherever it can run. On answers of 20 tokens or more it decodes at 190 tok/s at 4K and 131 tok/s at 128K. SGF decodes at 51–53 tok/s at every length from 4K to 1M, 50.7 at 2M and about 51 at 4M. Full KV’s prefill falls from about 25,000 tok/s at 4K to about 5,000 at 128K, while SGF reads at 720–1,000 tok/s at every length. One part of SGF’s work does grow with length: the write to orbital memory at the end of each answer, which takes a median of 0.04 s at 128K and 0.8 s at 4M, once per answer. Full KV’s per-token costs grow with length and SGF’s do not (§10).

---

## 6. RULER beyond the trained context

**Table 4. SGF past E2B’s 131,072-token trained context** (65 samples per length).

| Length | RULER average [95% CI] | Needle tasks (8) | vt | cwe | fwe | qa_1 | qa_2 | Wall time per sample |
|---|---|---|---|---|---|---|---|---|
| 128K (reference) | 87.1 [81.4, 92.3] | 99.4 | 52 | 78 | 67 | 80 | 60 | |
| 256K | 83.0 [77.8, 88.0] | 98.8 | 40 | 82 | 67 | 60 | 40 | |
| 512K | 84.6 [79.0, 90.2] | 99.4 | 40 | 52 | 93 | 80 | 40 | ~500–1,250 s |
| 1M | 86.3 [80.7, 91.7] | 99.4 | 52 | 68 | 67 | 80 | 60 | ~1,000–2,000 s (fwe 4,500 s before a speed fix) |
| 2M | 80.7 [75.2, 86.2] | 98.8 | 36 | 36 | 67 | 80 | 40 | ~2,000–2,800 s |

| Length | RULER average [95% CI] | Needle tasks (8) | vt | cwe | fwe | qa_1 | qa_2 | Wall time per sample |
|---|---|---|---|---|---|---|---|---|
| 4M | 82.4 [76.9, 88.0] | 99.4 | 32 | 38 | 87 | 80 | 40 | ~3,900–5,700 s |

The needle tasks hold at depth. Single, multi-key and multi-value needles score 100 at every length up to 4M. Multi-query scores 90–95: in one or two samples per length, one of the four values was missed, and §9 shows these are orbital recall’s own misses.

The average shows no significant decline past the trained context. Fitting it against $\log_2$ of the length from 128K to 2M gives −0.95 points per doubling (95% CI −2.65 to +0.84, bootstrapped over samples). We fixed the rule for 4M before running it: the same fit over 128K–4M, bootstrapped over samples and reported whatever it shows, with “no significant decline” claimed only if the 95% interval includes zero. Over 128K–4M the slope is −0.81 per doubling (95% CI −2.06 to +0.53). The interval includes zero, so by that rule there is no significant decline from the trained context to 4M. Over the whole range from 4K to 4M the slope is −0.61 per doubling (CI −1.09 to −0.13), against −3.4 per doubling for full KV from 4K to 128K.

What variation there is sits in the aggregation and reasoning tasks (variable tracking, common and frequent words, QA), which move by 16–32 points between neighboring lengths at five samples each. Section 9 traces those misses to the model’s use of recalled material.

Memory stays put. The resident state is 18.6 MB at 2M and at 4M. Orbital memory grows with the amount of unique text, to a median of 7.3 MB at 1M, 2M and 4M, and up to 26.2 MB at 2M and 52.4 MB at 4M for the densest samples, against full-KV caches of 12.9 GB and 25.8 GB. Time grows linearly: per-sample time doubles with length (single_1 takes about 1,000 s at 1M, 2,000 s at 2M and 4,000 s at 4M), and prefill holds at 750–850 tok/s.

**Comparison with published results.** Table 4b collects the published RULER results we found at long lengths. SGF’s curve is within about a point of MiniCPM-SALA at 1M (86.3 against 86.3) and 2M (80.7 against 81.6), and 2–3 points below it at 128K and 512K. MiniCPM-SALA is a 9B model converted to a sparse and linear hybrid with about 2T tokens of continued training; SGF runs on an unmodified model of about 2B effective parameters with no training. At 1M SGF is above the scores reported for Qwen3-235B-A22B (84.5), Gemini-1.5-Pro (85.0) and Qwen3-Next-80B-A3B (80.3), and below MiniMax-Text-01 (91.0), a 456B model trained for long context. Among methods that leave the model untrained, SGF is above ILRe at 1M (79.8–84.0 on an 8B model) and well above the training-free methods RecSA measured on the original Qwen3-4B (InfiniteHiP, DCA and InfLLM: 25.7–36.6 at 1M; InfiniteHiP and InfLLM 34.0 and 24.2 at 2M). It is also above RecSA itself (60.5 and 49.3), which trains its model. Each of those methods keeps the full KV cache or a component that grows with the input, while SGF’s resident memory does not grow. At 4M we found one other RULER result: SubQ Savant (Subquadratic, December 2026) reports 92.6, self-reported and from a model trained on multi-million-token sequences. We found no full RULER result at 4M from a method that does not train the model. The usual caveats apply: published figures are self-reported, sample counts differ (ours are 5 per task per length), and some sources define 1M as 1,000K tokens where we use 1,048,576.

**Table 4b. Published RULER results at long lengths.** Self-reported by each source; sample counts and exact lengths differ.

| System | Size | Training for long context | 128K | 512K | 1M | 2M | 4M |
|---|---|---|---|---|---|---|---|
| **SGF on Gemma 4 E2B (this work)** | ~2B effective | none | **87.1** | **84.6** | **86.3** | **80.7** | **82.4** |

| System | Size | Training for long context | 128K | 512K | 1M | 2M | 4M |
|---|---|---|---|---|---|---|---|
| Gemma 4 E2B, full KV (this work) | ~2B effective | trained to 128K | 72.5 | not run | not run | not run | not run |
| *Trained for long context* | | | | | | | |
| MiniCPM-SALA | 9B | ~2T tokens continued training | 89.4 | 87.1 | 86.3 | 81.6 | n/r |
| SubQ Savant (Subquadratic) | n/r | yes (trained on multi-million-token sequences) | 98.0 | n/r | n/r | n/r | 92.6 |
| MiniMax-Text-01 | 456B (45.9B active) | yes | 94.7 | 92.8 | 91.0 | n/r | n/r |
| Gemini-1.5-Pro (002) | n/r | yes | 91.7 | 86.1 | 85.0 | n/r | n/r |
| Qwen3-235B-A22B | 235B (22B active) | yes | n/r | 90.9 | 84.5 | n/r | n/r |
| Qwen3-Next-80B-A3B | 80B (3B active) | yes | n/r | 86.9 | 80.3 | n/r | n/r |
| Qwen3-30B-A3B-Instruct-2507 | 30B (3B active) | yes | n/r | 78.4 | 72.8 | n/r | n/r |
| RecSA on Qwen3-4B | 4B | 0.62B tokens | 83.3 | 69.7 | 60.5 | 49.3 | n/r |
| Dense + DCA on Qwen3-4B (via RecSA) | 4B | fine-tuned on RecSA’s training data | 78.5 | 58.0 | 40.0 | 27.6 | n/r |
| Qwen2.5-14B-Instruct-1M | 14B | yes | 92.2 | n/r | n/r | n/r | n/r |
| Qwen2.5-7B-Instruct-1M | 7B | yes | 84.4 | n/r | n/r | n/r | n/r |
| GLM-4-9B-Chat-1M | 9B | yes | 83.1 | n/r | n/r | n/r | n/r |
| Llama-3-8B-Gradient-1048K | 8B | yes | 77.0 | n/r | n/r | n/r | n/r |
| UltraLong-8B-1M, full KV (via ILRe) | 8B | yes | 70.2 | OOM | OOM | n/r | n/r |
| UltraLong-8B-1M / 2M / 4M | 8B | yes | averages only: 79.1 / 78.2 / 78.0 over all lengths up to 1M | | | | |
| *Trained to 128K, for reference* | | | | | | | |
| Gemma 4 E4B (Google) | ~4B effective | 128K model | 86.6 | n/r | n/r | n/r | n/r |
| Gemma 3 27B (Google) | 27B | 128K model | 66.0 | n/r | n/r | n/r | n/r |

| System | Size | Training for long context | 128K | 512K | 1M | 2M | 4M |
| --- | --- | --- | --- | --- | --- | --- | --- |
| GPT-4o-mini | n/r | 128K model | 65.8 | n/r | n/r | n/r | n/r |
| *Methods that do not train the model* | | | | | | | |
| ILRe + DCA on UltraLong-8B-1M | 8B | none (base trained to 1M) | 83.5 | 84.3 | 84.0 | n/r | n/r |
| ILRe on UltraLong-8B-1M | 8B | none (base trained to 1M) | 84.0 | 84.1 | 79.8 | n/r | n/r |
| DCA on Qwen3-4B (via RecSA) | 4B | none | 66.1 | 49.2 | 34.4 | n/r | n/r |
| InfiniteHiP on Qwen3-4B (via RecSA) | 4B | none | 63.7 | 49.4 | 36.6 | 34.0 | n/r |
| InfLLM on Qwen3-4B (via RecSA) | 4B | none | 29.3 | 27.4 | 25.7 | 24.2 | n/r |
| RAG on UltraLong-8B-1M (via ILRe) | 8B | none (base trained to 1M) | 57.9 | 48.1 | 48.4 | n/r | n/r |
| SnapKV / StreamingLLM on UltraLong-8B-1M (via ILRe) | 8B | none (base trained to 1M) | OOM | OOM | OOM | n/r | n/r |

Sources: MiniCPM-SALA (arXiv 2602.11761; the Qwen3 rows are as cited there from the Qwen3-Next documentation); Qwen2.5-1M technical report (arXiv 2501.15383, Table 4, RULER to 128K only); Gemma 4 technical report (arXiv 2607.02770, Table 9, without thinking); ILRe (arXiv 2508.17892); UltraLong (arXiv 2504.06214); MiniMax-01 (arXiv 2501.08313, which also reports the Gemini row); RecSA (arXiv 2611.07232, Table 1 and Tables B.1–B.2 at 131K, 524K, 1M and 2M, with 16 samples per task at 1M and 2M); SubQ Savant (Subquadratic launch page, 2 December 2026; no paper, sample counts not stated). UltraLong’s figures average every length up to 1M, which favors them in a point comparison. Apart from SGF, every method in the last group keeps the full KV cache or a component that grows with the input. n/r: not reported.

---

## 7. Fixed footprint at depth

RULER tests recall from one long input. This section tests the other half of a fixed footprint: whether a single conversation can run for millions of tokens without its memory use, speed or coherence drifting.

**Setup.** Both runs use one continuous scripted conversation of 20,000 turns (seed 1493) whose user turns drift from topic to topic, staying on the current topic cluster 70% of the time, with no test topics inserted. The model answers each turn in up to 500 new tokens (Llama-3.2-1B) or 1,024 (Gemma 4 E2B, thinking off). Both runs sample, at temperature 0.7 and top-p 0.9 with a fixed seed, as a deployed assistant would; RULER and deep4y decode greedily so they can be scored exactly. Llama-3.2-1B ran with a repetition penalty of 1.1 and a block on repeated 6-grams. Our runner turns both off for Gemma 4 by default, so no E2B run in this paper uses either. Metrics are logged every turn, and a manifest records a SHA-256 hash of every metrics and transcript block.

Orbital memory and orbital recall are switched off for these runs, so they measure the field alone: whether a conversation can run for millions of tokens on the field’s representation of its own history. Over 20,000 turns the field consolidates more and more history into the same space. If that representation were degrading, it would show up as failures, repetition or a lost thread that grow more common with depth. None of these appears. Orbital recall at depth is tested separately, by RULER to 4M (§6) and by deep4y (§8). The field’s size follows the model’s KV layout, not the length of the conversation. Llama-3.2-1B has 16 layers with 8 KV heads each, against E2B’s 15 KV-holding layers with one head each, so its resident state is larger (about 32 MB against 19 MB).

**Table 5. Llama-3.2-1B, 20,000 turns, 9,225,954 tokens** (per 2,000-turn block; medians).

| Turns | Full-KV cache at block end | SGF resident state (median / max) | Decode tok/s | Scorer flag rate |
| --- | --- | --- | --- | --- |
| 1–2,000 | 29.5 GB | 31.6 / 32.9 MB | 61.4 | 26.4% |
| 2,001–4,000 | 59.1 GB | 31.6 / 32.9 MB | 60.9 | 26.4% |
| 4,001–6,000 | 88.6 GB | 31.6 / 32.9 MB | 61.6 | 28.8% |
| 6,001–8,000 | 118.0 GB | 31.6 / 32.9 MB | 61.8 | 29.4% |
| 8,001–10,000 | 147.6 GB | 31.6 / 32.9 MB | 62.0 | 26.4% |
| 10,001–12,000 | 177.1 GB | 31.6 / 32.9 MB | 62.1 | 29.9% |
| 12,001–14,000 | 206.6 GB | 31.6 / 32.9 MB | 61.1 | 27.9% |
| 14,001–16,000 | 236.0 GB | 31.6 / 32.9 MB | 62.5 | 26.0% |
| 16,001–18,000 | 265.6 GB | 31.6 / 32.9 MB | 62.5 | 26.1% |
| 18,001–20,000 | 295.2 GB | 31.6 / 32.9 MB | 62.9 | 27.2% |

On Llama-3.2-1B the resident state has the same 31.6 MB median in the first 2,000 turns as in the last, where the full-KV cache for the same conversation would have reached about 295 GB (about 32 KB per token). Decode speed stays at 61–63 tok/s from the first block to the last, with a mean of 61.8.

The automatic coherence scorer flags 26–30% of turns, with no trend over 9.2M tokens. It is built to be sensitive, so we read a random sample of flagged turns by hand: 20 from the first 2,000 turns and 20 from the last 2,000, each judged against the topic the script had set (supplementary record S1). Three of the 40 were real failures (7.5%, with a 95% interval of roughly 3–20%). One answer drifted to a neighboring subject, one carried over the previous topic, and one broke down in its formatting. Two came from the first block and one from the last. The other 37 were coherent, on-topic answers that the scorer flagged because their wording differed from the topic phrase. That puts the real failure rate at about 2% of turns (27.5% flagged × 7.5%), with no increase from the first 2,000 turns to the last. Llama’s loop detector fires on 4.5% of turns (893 of 20,000), at the same rate in the first 2,000 turns as in the last (83 and 85). Those turns are part of the flag rate, and the five of them among the 40 read by hand were coherent answers, not loops.

**Table 5b. Gemma 4 E2B, 20,000 turns, 8,363,577 tokens** (same script, thinking off; per 2,000-turn block).

| Turns | Full-KV cache at block end | SGF resident state (median / max) | Decode tok/s | Scorer flag rate |
| --- | --- | --- | --- | --- |
| 1–2,000 | 5.0 GB | 19.08 / 19.88 MB | 54.5 | 29.6% |
| 2,001–4,000 | 10.1 GB | 19.08 / 19.87 MB | 54.9 | 31.1% |
| 4,001–6,000 | 15.1 GB | 19.08 / 19.89 MB | 54.8 | 32.1% |
| 6,001–8,000 | 20.3 GB | 19.07 / 19.87 MB | 54.3 | 32.6% |
| 8,001–10,000 | 25.3 GB | 19.11 / 19.89 MB | 54.1 | 29.2% |
| 10,001–12,000 | 30.2 GB | 19.09 / 19.88 MB | 53.9 | 31.9% |

| Turns | Full-KV cache at block end | SGF resident state (median / max) | Decode tok/s | Scorer flag rate |
| --- | --- | --- | --- | --- |
| 12,001–14,000 | 35.0 GB | 19.09 / 19.87 MB | 53.9 | 27.2% |
| 14,001–16,000 | 40.0 GB | 19.09 / 19.89 MB | 54.3 | 30.4% |
| 16,001–18,000 | 45.0 GB | 19.11 / 19.89 MB | 54.3 | 28.8% |
| 18,001–20,000 | 50.2 GB | 19.07 / 19.88 MB | 53.9 | 30.4% |

Gemma 4 E2B gives the same three flat lines. Its resident state has a median of 19.1 MB in every block (19.9 MB at most, with the codebook at full size), where the full-KV cache would have reached 50.2 GB at about 6.3 KB per token. It decodes at 54–55 tok/s in every block, 54.2 on average, and its answers average 390 tokens.

The flag rate stays between 27% and 33% with no trend. The degeneration and loop detectors fired on none of the 20,000 turns, with no repetition penalty or n-gram block in use. By the same hand-check as for Llama (S2), 5 of 40 flagged turns were real failures (12.5%, interval roughly 6–26%), three in the first block and two in the last. That is about 4% of all turns (30.3% × 12.5%, range roughly 2–8%), again with no rise with depth. Four of the five came on the script’s generic follow-up questions, where the model took “it” to mean the wider field and stayed there: asked for “the history of it” in a segment on habits, it gave the history of meditation, and in a segment on jazz it gave the history of music in general. The fifth was a whole segment that stayed on the previous topic. None was a loop or garbled text. The two models’ failure rates, 3 of 40 and 5 of 40, fall within each other’s intervals.

E2B decodes at 54 tok/s in this run, below the 65–67 tok/s the same build reaches in deep4y (§8), because this run samples. The model forward pass (11.3 ms per token) and SGF’s own per-token work (about 7 ms) are the same as in the greedy runs. The extra 3.3 ms or so per token is the CPU sampler, which computes a softmax and top-p cut over Gemma 4’s 262K-token vocabulary where greedy decoding needs a single argmax. Llama-3.2-1B’s vocabulary is half that size. Turning thinking on or off changes speed by only about 2 tok/s on this build (65.1 off, 67.5 on).

---

## 8. Orbital recall in long conversation (deep4y)

RULER asks about a single long input. Real use looks more like a long conversation, where facts are mentioned once, in passing, and asked about weeks or years later, often after they have changed. deep4y tests that.

**The suite.** deep4y is one continuous scripted conversation of 5,906 turns covering four simulated years of a family’s life, 2027 to 2030, in about 2.1M tokens. Facts arrive in ordinary user messages with nothing marking them as worth remembering (“the second water heater quote from Bluestone Plumbing: $1,425 and they can do it monday”), among everyday filler. 424 questions ask about them later, sometimes years later and often indirectly (“what did the water heater end up costing”). For 234 of the 424 there is an earlier competing value, such as a superseded quote, a moved date, or last year’s answer to this year’s question. Each question is scored by how old the fact was when asked (0–3 months, 3–12 months, 1–2 years, 2 years or more). The first year (2027, 1,519 turns) is our earlier year1 suite, unchanged.

**Scoring.** An automatic scorer checks each answer for an accepted value. It is too generous: an answer that says it does not have the fact, or asks “which one did you mean?”, passes as long as it quotes the value. We read every such pass by hand and counted it as a miss, along with passes matched only by part of a wrong value (“7:30” for “at 7”). The records are supplementary files S3 and S4.

**Table 6. deep4y on Gemma 4 E2B, hand-checked** (424 questions; same build for both arms; greedy decoding; answers up to 1,024 tokens).

| | Thinking on | Thinking off |
| --- | --- | --- |
| **Correct** | **301 (71.0%)** | **230 (54.2%)** |
| 2027 (114) | 95 | 75 |
| 2028 (106) | 71 | 47 |
| 2029 (107) | 76 | 54 |
| 2030 (97) | 59 | 54 |
| Fact 0–3 months old (331) | 244 | 189 |
| 3–12 months (39) | 29 | 21 |
| 1–2 years (28) | 17 | 9 |
| 2+ years (26) | 11 | 11 |
| With an earlier competing value (234) | 152 | 110 |
| Without (190) | 149 | 120 |
| **Right value in what orbital recall delivered** | **333** | **333** |
| Automatic scorer, before hand-check | 308 | 270 |
| Conversation tokens (with thinking) | 2.02M (3.78M) | 2.17M |
| Resident state (median) | 18.6 MB | 18.5 MB |

An earlier thinking-on run, on the last build before the RULER work, scored 293 (69.1%) with the right value recalled for 331 questions, so the RULER-era builds changed conversation results very little.

**Orbital recall does not depend on the model’s reasoning mode.** With thinking on and with it off, the right value was among the recalled facts for exactly the same number of questions, 333 of 424 (78.5%). The 71-question gap in correct answers lies entirely in what the model did with what it was given.

**Without thinking, the model often denies what it has been given.** With thinking off, 30 answers state the right value while telling the user the model does not have it: “I apologize, but I don’t have any record of who is in your study group. You mentioned … **Dana and Marcus** …”. We count these as misses. With thinking on, 6 answers do the same. Counting them as answers would give 307 (72.4%) with thinking on and 260 (61.3%) with it off.

**Changed facts are where reasoning matters most.** When an earlier value competes, the model answers 65% correctly with thinking on (152 of 234) and 47% (110) without. When none competes, the figures are 78% and 63%. Orbital recall supplies both values along with when each was said; telling the current one from the superseded one is the model’s job, and the step where thinking helps most.

**Depth.** Facts stated two or more years before the question, about 1M tokens or more back in the conversation, are answered 11 times out of 26 with and without thinking. Facts one to two years old are answered 17 times out of 28 with thinking. By year, thinking on scores 83.3% in 2027, then 67.0%, 71.0% and 60.8%; thinking off scores 65.8%, then 44.3%, 50.5% and 55.7%. The drop after 2027 is not an effect of depth. 2027 is the year1 suite that the memory rules were developed against over many runs, and 2028–2030 were added later. Across those three later years, as the conversation grows from about 0.5M to 2.1M tokens, thinking-on accuracy stays between 61% and 71% with no downward trend. Together 2028–2030 score 206 of 310 (66.5%) with thinking on and 155 (50.0%) without. They are not strictly held out, since two general fixes (to date wording, and to preferring the newest value of a kind) followed the first deep4y run on them.

**The field holds exact details too.** In each run, ten correct answers (10 of 230 with thinking off, 10 of 301 with it on; 12 distinct questions in all) give a value that was not among the recalled facts. We traced each value back to the last time it was anywhere in the model’s context: in the user’s message, in the model’s own answer, or among recalled facts on an earlier turn (S5). That was between 7 turns (about 2,400 tokens) and about 710 turns (about 240,000 tokens) before the question, far outside the exact window, so the value came from the field. Three were last in view more than 128K tokens back, beyond the model’s trained context: a wedding venue at 145–158K tokens, an oil-change cost at 187K, and a marina name at 230–241K. In every case orbital recall brought back a different part of the same statement, such as “budget is $25” for “I drew Gloria” and “we’re driving up the 17th” for the wedding venue, and the field supplied the value. Twice, orbital recall delivered a competing wrong value (the previous year’s oil-change cost, another trip’s flight confirmation) and the model still answered with the right one, which was held only in the field.

**The same pattern as RULER.** Here too orbital recall delivers more than the model uses (§9). On a 2B-class model the remaining errors are the model’s own: reading a fact it was handed, and choosing between an old value and a new one.

---

## 9. Error analysis

For the RULER misses from 512K to 4M we checked two things: whether the material needed for the answer was among what orbital recall delivered (from the orbital recall log for that sample), and what the model then wrote.

**Variable tracking (512K to 4M; 20 samples).** All five variables in the chain were among the recalled material in all 20 samples. The model listed one or two of the five in 18 samples and all five in 2. This limit belongs to the model and shows without SGF: with the full text in view, E2B scores 0–12 on this task at every length up to 128K.

**Common words.** All ten correct words were among the recalled material in all 20 samples from 512K to 4M. Every zero (two at 512K, one at 1M, three at 2M, three at 4M) comes from the model repeating the answer to the worked example that RULER places at the start of the prompt instead of reading the list. Leaving those samples out, common words scores 86.7, 85, 90 and 95. Full KV does the same thing: at 128K all five full-KV samples repeat the worked example (scoring 2), and one does at 16K. At shorter lengths both arms also show a second failure, asking the user to provide the list.

**Frequent words.** In all 10 misses between 512K and 4M, the three reference words were among the recalled material. The model then ranked them wrongly, or fell into repeating one word with falling counts (“bqjsct 11 oqbouf 8 bqjsct 7 bqjsct 7 …”). Ranking by frequency across a whole text is also where a bounded footprint is approximate, and full KV leads on this task at every length it can run (§10).

**Question answering.** Most QA misses are shared by both arms. From 8K on, both answer “No” to HotpotQA question 0 (reference “yes”), both miss “Chief of Protocol” (question 1) at most lengths, and both are marked wrong for answering “Greenwich Village” where the reference is “Greenwich Village, New York City” (question 4). RULER uses the same five QA questions at every length, and SGF misses the same ones at 512K, 1M, 2M and 4M: QA_1 question 2 (Denmark, Iceland and Norway, to which the model answers “Norse” at 1M, 2M and 4M), QA_2 questions 0 and 1, and question 4 at 512K, 2M and 4M. Full KV misses questions 0 and 1 at most lengths as well. At depth, the passage holding the reference answer was not among the recalled material for these questions (the yes/no question cannot be checked by string). Here orbital recall did not deliver the passage, on questions the model also gets wrong with the whole text in view.

**Multi-query: orbital recall’s own misses.** Each multi-query miss is one value out of four (two samples at 2M, one at 512K, one at 1M, one at 4M). In all five, the missing value was not among the recalled material; orbital recall brought back three of the four needles. These misses are SGF’s, not the model’s.

**The same samples with thinking on.** We ran the 20-sample set once at 8K with the model’s thinking mode on. The inputs and orbital recall were the same; only the model’s reasoning changed. Variable tracking rose to 94 from 41, common words to 95 from 70 and frequent words to 100 from 75, for an average of 89.0 [86.3, 91.6] against 82.4. The tasks where SGF trails full KV with thinking off are the ones where the limit is the model’s use of recalled material. (QA_2 question 12 came back empty after 501 tokens of thinking.)

**Summary.** On the aggregation and tracing tasks (variable tracking, common and frequent words), the misses at depth come from the model’s use of material orbital recall delivered. The misses that belong to orbital recall are few and specific: one value out of four in five multi-query samples, and the passages for a handful of QA questions the model also gets wrong under full KV. We therefore expect the reported scores to be a lower bound for SGF. A model that made fuller use of the recalled material would score higher with the same SGF.

---

## 10. Limitations

**Speed.** Full KV is faster wherever it can run. On RULER answers it decodes at 190 tok/s at 4K and 131 at 128K, against SGF’s flat 51–53, and its prefill runs at 25,000 down to 5,000 tok/s against SGF’s 720–1,000. Reading a 2M-token input takes SGF 40–45 minutes, and a 4M-token input 65–95 minutes. In conversation SGF decodes at 65–67 tok/s with greedy decoding (§8) and 54 with sampling (§7), the difference being the CPU sampler over a 262K-token vocabulary. Much of SGF’s per-token work runs on the CPU between GPU steps, and moving more of it onto the GPU is the main engineering goal of our continuing work. SGF’s per-token costs do not grow with length; the memory write at the end of each answer does, to under a second at 4M.

**No component ablations.** SGF is designed and evaluated as one system, and we do not report RULER results with parts of it disabled. The depth runs (§7) isolate the field, but no run isolates orbital recall, and we do not compare rehydration as keys and values against inserting the same records as prompt text. The comparisons that bound its contribution are full KV (the same model with everything in view) and a streaming cache of equal memory.

**No merging-based or compaction baseline.** The equal-memory baseline is a streaming cache, the simplest bounded cache. We do not compare against fixed-budget caches that merge or compact, such as AsymKV, KVSlimmer, InfiniPot or LaCache, at the same budget. None of them reports RULER at the lengths studied here, and running them on E2B at equal memory is the most informative baseline still missing.

**Exact counting over a whole text.** Counting every occurrence across millions of tokens is not something a fixed footprint can hold exactly. Full KV leads on frequent words at every length, and by more from 32K.

**Sample sizes.** Lengths beyond the trained context have 5 samples per task (65 per length), and 8K and 32K have 20 per task (Table 1b). We report intervals throughout.

**Model scale.** We evaluate at 1–2B: one model on RULER (Gemma 4 E2B) and a second family (Llama-3.2-1B) for depth. SGF is not specific to small models, but we have not yet tested larger ones.

**Benchmark coverage.** RULER is synthetic, and deep4y is our own suite, scored by us. We have not evaluated on natural long-document benchmarks such as LongBench v2, or on public conversational-memory benchmarks such as LongMemEval or LoCoMo.

**Development used RULER.** Orbital recall’s rules were developed on earlier RULER runs, before the experiments reported here, and those runs stayed well below 128K so that we could iterate quickly. The configuration was then frozen and used unchanged in every run in this paper; the only later changes were to prefill speed, and each was checked to give byte-identical answers and memory stores. RULER’s generator uses a fixed seed, so at the shorter lengths some samples repeat ones seen in development. On the 195 new samples per length at 8K and 32K (Table 1b), SGF scores within 1–4 points of its score on the original samples, as full KV does. From 128K to 4M the method was never run during development, so every sample there is new to it.

**Self-reported results.** Every result here is our own. We plan independent verification by an outside lab after publication; until then, the released plans, seeds, answers and logs (§11) let any reader check every number.

**Memory paging at depth.** Beyond about 512K, orbital memory pages to disk under its RAM budget. Shorter lengths do not exercise this path.

**Scoring artifacts.** We count RULER’s scoring artifacts as RULER counts them, and report the hand-checked difference where it matters (§4).

---

## 11. Reproducibility

Every number in this paper traces to a run folder listed in Appendix A, and the hand-check records are the supplementary files S1–S6. The reference package is available from SemGrav’s website, semgrav.ai. It was built from the run folders by a script, so that its contents are produced the same way for every run. It contains the RULER plans and generator settings, with a hash of every sample’s input so that inputs can be regenerated from RULER’s official generator and checked to be the same in every arm; every answer and its score in every arm; transcripts of the deep4y and depth runs, with the logger’s annotations of what memory kept and recalled removed; per-sample and per-turn measurements under neutral names (wall time, prefill and decode rate, resident state, orbital memory on disk and the full-KV equivalent); the deep4y answer key, scorer and per-question scores, automatic and hand-checked; the complete logs of the full-KV and streaming arms, which use stock llama-server and no SGF code; the system prompt of every run; and the supplementary records S1–S6.

Because the method is patent pending, we do not release SGF’s code, memory files, orbital recall and event logs, or internal metrics. Section 3 describes the method.

Readers can submit their own inputs, including RULER samples generated with a seed of their choosing, and we will run them as our hardware allows. We cannot promise to run every submission or to return results quickly. Submissions are run in the order received, and every result we produce is published with its input hash and score, including misses. Researchers and organizations can also run SGF themselves on their own hardware under an NDA; we plan an independent evaluation of this kind, on data the evaluator generates and scores.

---

## 12. Conclusion

A fixed memory footprint is usually taken to mean forgetting: whatever a bounded cache does not keep, the model cannot answer about. These results show it does not have to. With a resident state of about 19 MB that does not change from 4K to 4M tokens, an unmodified 2B-class model matches or beats its own full-KV cache through its trained context and reads thirty-two times past that context with no significant decline. At 2M it comes within about a point of the strongest published result, from a 9B model retrained on two trillion tokens, and well above the training-free methods measured at that length. A streaming cache of the same size, which keeps only the start and the most recent tokens, falls to near zero on the same tasks. Across 8–9M-token conversations on two model families, memory, speed and the real failure rate hold flat from the first turn to the last.

The two tiers produce these results together. The field is a full representation of the history in a fixed space, not a window and not a subset of the tokens that happened to survive. On its own it carries 8–9M-token conversations with no drift in memory, speed or failure rate (§7), and in the four-year conversation it supplied exact values that orbital recall had not delivered, from as far as 240,000 tokens back (§8). Orbital memory and orbital recall add what a fixed-size representation cannot hold word for word: the cache layer keeps the exact details for itself and brings them back when a later turn needs them, with no separate retrieval system and nothing pasted into the prompt.

The error analysis shows where the remaining gap lies. On the tracing and aggregation tasks, and in the four-year conversation, orbital recall delivered the material and the 2B model did not make full use of it. The same 333 of 424 facts were recalled with and without thinking, and thinking alone moved correct answers from 54% to 71%. We therefore expect these scores to be a lower bound. A larger model, or a better reader of the same material, should do better with the same SGF, while the memory saved grows with the model’s KV width.

Four pieces of work follow. The first is larger models, where full KV is most expensive. The second is moving more of SGF’s per-token work onto the GPU, which is where most of the speed gap lies. The third is a held-out deep4y variant on a fresh seed, and the fourth an independent evaluation on data an outside lab generates and scores.

---

## Appendix A. Run index and supplementary records

Every number in the paper traces to one of these run folders. The paths are the lab’s; the reference package (§11) maps each to its files. The supplementary records are in the package’s `supplementary/` folder.

| Result | Run folder(s) |
| --- | --- |
| RULER, full KV, 4K–128K (Tables 1–3) | `logs/ruler/r001_baseline` |
| RULER, streaming at equal memory, 4K–128K | `logs/ruler/r001_streaming` |
| RULER, SGF, 4K–1M | `logs/ruler/r010_SGF_S84_4` |
| RULER, SGF, 2M | `logs/ruler/r010_SGF_S84_5` |
| RULER, SGF, 4M (the folder also holds 4K–2M, carried over from the two above) | `logs/ruler/r010_SGF_S84_6` |
| 20-sample set at 8K and 32K (Table 1b) | `logs/ruler/r012_SGF_NewSeed`, `r012_FKV_NewSeed`, `r012_STRM_NewSeed` |
| 20-sample set at 8K, thinking on (§9) | `logs/ruler/r011_SGF_NewSeed` |
| Depth, Llama-3.2-1B, 9.23M tokens (Table 5) | `logs/exp_200/029` |
| Depth, Gemma 4 E2B, 8.36M tokens (Table 5b) | `logs/exp_301/001` |
| deep4y, thinking off and on (Table 6) | `logs/exp_300/001`, `logs/exp_300/002` |
| deep4y, earlier build, thinking on | `logs/exp_203/023` |

| Record | Contents | File |
| --- | --- | --- |
| S1 | Hand-check of flagged turns, Llama-3.2-1B depth run | `supplementary/S1_handcheck_depth_llama32_1b.md` |
| S2 | Hand-check of flagged turns, Gemma 4 E2B depth run | `supplementary/S2_handcheck_depth_gemma4_e2b.md` |
| S3 | deep4y hand-check, thinking off | `supplementary/S3_handcheck_deep4y_thinking_off.md` |
| S4 | deep4y hand-check, thinking on | `supplementary/S4_handcheck_deep4y_thinking_on.md` |
| S5 | deep4y correct answers whose value orbital recall did not deliver | `supplementary/S5_deep4y_values_from_the_field.md` |
| S6 | Literature check: queries and per-paper notes | `supplementary/S6_literature_check_ruler.md` |

---

## Appendix B. How the literature was checked

The comparisons in §2 and §6, and contribution 4, rest on searches of arXiv and the web: 22 queries in two passes on 2026-12-04 and 19 more on 2026-12-08, combining RULER and lengths of 1M, 2M and 4M with training-free methods, context extension, sparse attention, KV cache compression, offloading, fixed-size memory and recent long-context model releases, together with public RULER leaderboards. A further check on 2026-12-09 covered KV-cache merging and fixed-budget caches (AsymKV, KVSlimmer, InfiniPot, GRKV and related work) and the training status of each row in the comparison table. We then read each candidate paper’s results and how it handles memory. A search can only show what it found, which is why the claim is worded “among the results we found”. The queries and notes on each paper are in S6.

---